\documentclass[pdflatex,sn-mathphys-num]{sn-jnl}

\usepackage{graphicx}%
\usepackage{multirow}%
\usepackage{amsmath,amssymb,amsfonts}%
\usepackage{amsthm}%
\usepackage{mathrsfs}%
\usepackage[title]{appendix}%
\usepackage{xcolor}%
\usepackage{textcomp}%
\usepackage{manyfoot}%
\usepackage{booktabs}%
\usepackage{algorithm}%
\usepackage{algorithmicx}%
\usepackage{algpseudocode}%
\usepackage{listings}%
\usepackage{tikz}
\usetikzlibrary{decorations.pathreplacing, positioning, shapes, arrows.meta}
\tikzset{>={Latex[length=1.5mm, width=1mm]}}

\usepackage{layouts}

\theoremstyle{thmstyleone}%
\theoremstyle{thmstyletwo}%

\theoremstyle{thmstylethree}%
\DeclareMathOperator*{\argmin}{arg\,min}
\DeclareMathOperator*{\argmax}{arg\,max}
\begin{document}

\title[Bayesian Physics-Informed Neural Networks]{Bayesian Physics-Informed Neural Networks in Fire Front Prediction}


\author*[1]{\fnm{Joel Janek} \sur{Dabrowski}}\email{joel.dabrowski@data61.csiro.au}

\author[1]{\fnm{Dan} \sur{Pagendam}}\email{dan.pagendam@data61.csiro.au}

\affil[1]{\orgdiv{Data61}, \orgname{CSIRO}, \orgaddress{\city{Dutton Park}, \postcode{4102}, \state{QLD}, \country{Australia}}}


\abstract{Physics-Informed Neural Networks (PINNs) are powerful black-box models that can be used to learn the dynamics of complex physical processes such as the spread of wildfires.  Once these models are trained as Bayesian statistical models, they are useful as fast, approximate surrogate models that provide ensembles of predictions that aid in quantifying predictive uncertainty.  Bayesian Physics Informed Neural Networks (B-PINNs) extend the PINN by introducing uncertainty around the neural network parameters and training the model using methods such as Variational Inference (VI).  This makes B-PINNs appealing as components of Bayesian hierarchical models (BHMs) for better understanding the dynamics of wildfires, and in real-time data-assimilation pipelines for rapid response planning.  In this work, we explore: (i) how a B-PINN can be trained to mimic the behavior of a commonly used physical model for wildfire spread; (ii) some best practice principles that one should adopt when building a B-PINN; and (iii) two useful B-PINN architectures for wildfires.}




\maketitle

\section{Introduction}\label{sec1}

Physics-Informed Neural Networks (PINNs) were popularised by \cite{raissi2019pinn} as a way to empirically encode the dynamics of physical equations into modern neural networks.  Since then, they have seen uptake in a wide range of applications including groundwater hydrology \cite{cuomo2023groundwater_pinn}, atmospheric transport of particulates \cite{molina_catricheo2024dust_pinn}, soft robotics \cite{wang2024pinnray}, modeling turbulent flows \cite{patel2024turbulence_pinn}, and the spread of disease in populations \cite{zhang2024pinn_epidemic}.

PINNs have also seen application in the modeling and prediction of wildfire spread.  \citet{bottero2020wildfire_piml} used a PINN as a surrogate for computationally expensive parts of a wildfire simulator to enable their use in real-time fire response planning.  \citet{dabrowski2023wildfire_bpinn} demonstrated how a Bayesian PINN (B-PINN) could be used for firefront prediction, uncertainty quantification, and data-assimilation.  \citet{vogiatzoglou2024wildfire_pinn} used PINNs for inverse modeling of the parameters governing fire spread.

B-PINNs \cite{yang2021bpinns} were introduced for the purpose of doing forward and inverse modeling where we have well-understood, governing physical equations but our observations of the system are subject to noise.  We assume that we have a phenomena (such as a fire) that evolves according to a partial differential equation (PDE) and its boundary conditions:

\begin{align}
\mathscr{N}({u}(\boldsymbol{s}, t), \boldsymbol{\lambda}) = f(\boldsymbol{s}, t), \quad (\boldsymbol{s}, t) \in D, \label{diff_operator} \\
\mathscr{B}({u}(\boldsymbol{s}, t), \boldsymbol{\lambda}) = b(\boldsymbol{s}, t), \quad (\boldsymbol{s}, t) \in B. \label{boundary_operator}
\end{align}

\noindent Here, $\boldsymbol{s} = (x, y)^{\top}$ is a spatial coordinate, $t$ is time, ${u}(\boldsymbol{s}, t)$ is the solution of the PDE, $\boldsymbol{\lambda}$ is a vector of physical parameters, $\mathscr{N}$ and $\mathscr{B}$ are differential operators, $D$ is the physical domain of the phenomena, $B$ is the domain boundary, $f(\boldsymbol{s}, t)$ is the system forcing term and $b(\boldsymbol{s}, t)$ defines the boundary conditions.

Suppose that we observe data $\mathcal{D} = \{ \mathcal{D}_u, \mathcal{D}_f, \mathcal{D}_b \}$, that  correspond to measurements of the system state, the forcing term, and the boundary condition, respectively.  We define these datasets as

\begin{align}
\mathcal{D}_u &= \{ (\boldsymbol{s}^{_{(k)}}_u, t^{_{(k)}}_u, {u}^{\star}(\boldsymbol{s}^{_{(k)}}_u, t^{_{(k)}}_u)\}_{k = 1}^{N_u}, \label{firefront_data} \\
\mathcal{D}_f &= \{ (\boldsymbol{s}^{_{(k)}}_f, t^{_{(k)}}_f, {f}^{\star}(\boldsymbol{s}^{_{(k)}}_f, t^{_{(k)}}_f)\}_{k = 1}^{N_f}, \quad \textup{and} \label{forcing_data}\\
\mathcal{D}_b &= \{ (\boldsymbol{s}^{_{(k)}}_b, t^{_{(k)}}_b, {b}^{\star}(\boldsymbol{s}^{_{(k)}}_b, t^{_{(k)}}_b)\}_{k = 1}^{N_b}. \label{boundary_data}
\end{align}

\noindent where ${u}^{\star}(\cdot)$, ${f}^{\star}(\cdot)$, and ${b}^{\star}(\cdot)$ denote noisy observations of the fire-front, exogenous forcing terms, and boundary conditions (at specified points in space and time), respectively.

  We usually want to use these observations to do one or both of: (i) predict the dynamics of the system as it evolves in space-time (forward modeling); or (ii) estimate the parameters, $\boldsymbol{\lambda}$, that underpin the dynamics of the system (inverse modeling).  In the case of (i), we may have a good understanding of the physical parameters, but wish to reconstruct (and potentially forecast) the evolution of a fire front over space and time.  For (ii) we may be less confident about the physical parameters of the system, such as the fuel load and the rate of fire spread and wish to use the data to infer probability distributions for these quantities.  In data-assimilation pipelines that could be used to aid fire forecasting and response planning, we might wish to undertake (i) or both (i) and (ii).

In what follows, we discuss the details of constructing a B-PINN for predicting the evolution of a firefront (forward modeling) and show how some of the deficiencies highlighted in our previous work \cite{dabrowski2023wildfire_bpinn} can be overcome by adopting best-practice principles and changes of architecture.  For this latter aspect, we explore two architectures that can be used for this B-PINN and discuss their potential in both forward and inverse modeling contexts.

\section{Constructing a B-PINN for Fire Front Evolution}\label{sec2}

There are three required components to building a B-PINN to accurately predict the evolution of a fire front: (i) a physical model for the fire front; (ii) a Bayesian neural network architecture that will act as a prior, assimilating the data $\mathcal{D}$, to learn a posterior distribution over hyperparameters for a surrogate of the underlying physical model; and (iii) a likelihood function that connects the observed data to the physical constraints that underpin the evolution of the fire front over space and time.  In the following three subsections, we will look at these three components in greater detail.

\subsection{A Physical Model for Fire Front Evolution}
Evolution of a fire front in space and time is commonly undertaken using the level set equation \cite{osher1988fronts, mallet2009levelsetfire}.  The Hamilton-Jacobi formulation of the equation is written:

\begin{align}\label{basicLevelSet}
\frac{\partial u}{\partial t} + F || \nabla u || = 0,
\end{align}

\noindent where $u := u(\boldsymbol{s}, t)$ has been adopted for notational simplicity, $F := F(\boldsymbol{s}, t)$ denotes a (potentially) spatio-temporally varying field for the rate of spread along the normal vector to the fire-front, and $\nabla u := (\frac{\partial u}{\partial x}, \frac{\partial u}{\partial y})^{\top}$.  The fire front at time $t$ is defined by the closed curve $\Gamma_t = \{ \boldsymbol{s} | u(\boldsymbol{s}, t) = 0 \}$, that is also referred to as the \emph{zero-level-set}.

Following the Rothermel rate-of-spread model for fires \cite{rothermel1972model}, the rate of spread $F(\boldsymbol{s}, t)$ can be decomposed into three components, allowing us to propose a more detailed version of the level set equation as

\begin{align}\label{workingModel}
\frac{\partial u}{\partial t} + \lambda_1 (1 + \lambda_2 + \lambda_3) || \nabla u || = 0,
\end{align}

\noindent where $\lambda_1 := \lambda_1(\boldsymbol{s}, t)$ is a scalar-valued field defining the rate of spread in absence of wind and slope, $\lambda_2 := \lambda_2(\boldsymbol{s}, t, u, \mathbf{w})$ is the wind-driven spread factor, $\lambda_3 := \lambda_3(\boldsymbol{s}, t, u, \mathbf{g})$ is the topographic slope spread factor, $\mathbf{w} := \mathbf{w}(\boldsymbol{s}, t) = (w_x(\boldsymbol{s}, t), w_y(\boldsymbol{s}, t))^{\top}$ is the wind vector field, and $\mathbf{g}(\boldsymbol{s}, t) = (g_x(\boldsymbol{s}, t), g_y(\boldsymbol{s}, t))^{\top}$ is a vector for the topographic slope (defined as $\nabla z(\boldsymbol{s})$, where $z$ is the topographic elevation; most likely invariant over $t$).

\noindent Empirically derived formulas for $\lambda_2$ and $\lambda_3$ were defined in \cite{rothermel1972model}.  How well these relationships hold-up in different conditions is not a focus of this chapter, but is a valid question for the modeler to consider. The The wind factor given by \cite{rothermel1972model} is defined as 
\begin{align}\label{rothermel1}
    \lambda_2(\boldsymbol{s}, t, u, \mathbf{w}) = C (\max(0, \mathbf{w} \cdot \hat{\mathbf{n}}))^B \left( \frac{\gamma}{\gamma_\text{op}} \right)^{-E},
\end{align}
where $\hat{\mathbf{n}}:= \frac{\nabla u}{|| \nabla u ||}$ is the unit normal vector, $\gamma$ is the packing ratio of fuel (fraction of the fuel array volume that is occupied by fuel), and $\gamma_\text{op}$ is the optimal packing ratio of the fuel.  The parameters of the empirical relationship for $\lambda_2$ are defined in \cite{rothermel1972model} as

\begin{align}
    & C = 7.47 \exp(-0.133 \kappa^{0.55}), \\
    & B = 0.02526 \kappa^{0.54}, \\
    & E = 0.715 \exp(-3.59 \times 10^{-4} \kappa), \\
    & \gamma_\text{op} = 3.348 \kappa^{-0.8189},
\end{align}
\noindent where $\kappa$ is the fuel particle surface-area-to-volume ratio  at location $\boldsymbol{s}$ and time $t$.  The slope factor is defined in \cite{rothermel1972model} through the empirical relationship

\begin{align}\label{rothermel2}
    \lambda_3(\boldsymbol{s}, t, u, \mathbf{g}) = 5.275 \gamma^{-0.3} ( \max(0, \mathbf{g} \cdot \hat{\mathbf{n}}))^2.
\end{align}

An important boundary condition that we will need to include in our model is the level set function at $t = 0$.  The main properties of the level set function are that it is zero on the fire-front, negative on the interior of the front and positive exterior to the front \cite{osher2003level}.  We denote this initial fire-front as $\Gamma_0$.  A common approach is to use a signed-distance function that provides the shortest distance $d$ from any location $\boldsymbol{s}$ to the fire-front

\begin{align}
u_0 := u(\mathbf{s}, t = 0) = \begin{cases} d(x, y) \quad &\forall \boldsymbol{s} \textup{ internal to } \Gamma_0,  \\ 0 \quad &\forall \boldsymbol{s} \in \Gamma_0, \\ -d(x,y) \quad &\forall \boldsymbol{s} \textup{ external to } \Gamma_0.  \end{cases}
\end{align}

\noindent Since the level set equation is dependent upon $||\nabla u||$ we also assume the boundary condition $||\nabla u(\boldsymbol{s}, 0)|| = 1$ ($\forall \boldsymbol{s}$), which follows from the definition of the signed-distance function.  Some further considerations regarding the use of boundary conditions in training a B-PINN are covered in Section \ref{Best::Boundary Conditions}.

\subsection{Bayesian Neural Network Architectures}\label{BNN}

As mentioned earlier, a neural network architecture is used to represent the prior and posterior over the spatio-temporal dynamics of the fire front evolution.  In principle, any suitable architecture could be used, but a simple feed-forward neural network (FFNN) is an excellent candidate, which we can write mathematically as

\begin{align}\label{FFNN}
    \mathbf{h}_1 &= \sigma(\mathbf{W}_1 \boldsymbol{x} + \mathbf{b}_1), \notag \\
    \mathbf{h}_i &= \sigma(\mathbf{W}_i \mathbf{h}_{i - 1} + \mathbf{b}_i), \quad (i = 2, \dots, H), \\
    \tilde{u} &= \mathbf{W}_{H + 1} \mathbf{h}_{H} + \mathbf{b}_{H + 1}, \notag
\end{align}

\noindent where $\boldsymbol{x} \in \mathbb{R}^{D_x}$ is a vector of inputs to the neural network; $\tilde{u} \in \mathbb{R}$ is a scalar prediction of the level set equation; $\mathbf{h}_i \in \mathbb{R}^{D_{h_i}}$ is a vector for the $i$th hidden layer of the neural network ($i = 1, \dots, H$); $\mathbf{W}_i$ is a $D_{h_i} \times D_{h_{i - 1}}$ matrix (defining $D_{h_0} := D_{x}$ and $D_{h_{H+1}}:= 1$) of learnable weights; and $\mathbf{b}_i \in \mathbb{R}^{D_{h_i}}$ $(i = 1, \dots, H + 1)$ is the vector of learnable bias parameters in layer $i$ (a scalar parameter in layer $H + 1$).  For simplicity, we can omit the detail of (\ref{FFNN}) and henceforth write the output of the neural network as $\tilde{u}(\boldsymbol{x})$.

In the simplest formulation of the B-PINN, we would specify $\boldsymbol{x} = (x, y, t)^{\top}$, so that the input to the neural network is a coordinate in space-time.  A B-PINN formulated in this way is built for a specific fire scenario in mind (i.e. a single set of initial conditions, wind conditions, fuel loads, and topography) and can be used for data assimilation where there is interest in state estimation \cite{dabrowski2023wildfire_bpinn}.  It is also possible to include other components in $\boldsymbol{x}$, such as the previously mentioned initial conditions, wind conditions, fuel loads, and topography.  A B-PINN of this form can then be trained to mimic a wide variety of fire scenarios and ultimately finds itself useful as a general-purpose surrogate model. A B-PINN surrogate model has uses in inverse modeling (i.e. where the interest is inferring wind direction, fuel loads, etc), or for data assimilation where there is interest in both state and parameter estimation.

Due to the automatic differentiability of quantities in modern neural network implementations \cite{baydin2018automatic}, the output, $\tilde{u}(\boldsymbol{x})$, can be used to also predict all of the quantities that make up the differential equation described in (\ref{workingModel}), namely: $\frac{\partial \tilde{u}(\boldsymbol{x})}{\partial t}$, and $\nabla \tilde{u}(\boldsymbol{x}) = (\frac{\partial \tilde{u}(\boldsymbol{x})}{\partial x}, \frac{\partial \tilde{u}(\boldsymbol{x})}{\partial y})^{\top}$.  This approach was popularised by \citet{raissi2019pinn} who used the neural network output and its derivatives to target a squared-error loss that was aligned with the defining laws of a physical process, which for this example is:

\begin{align}\label{physics_loss}
r(\boldsymbol{s}, t)^2 = \left( \frac{\partial \tilde{u}}{\partial t} + \lambda_1(1 + \lambda_2 + \lambda_3) ||\nabla \tilde{u}|| \right)^2.
\end{align}

The formulation presented thus far appears to be a deterministic function, but framing this as a Bayesian statistical model is integral to a B-PINN.  The Bayesian formulation in achieved by specifying a parameter model (or \emph{prior} distribution) for all of the weight and bias parameters that were introduced in (\ref{FFNN}).  For example, we might use independent Gaussian priors on each component, as used in \cite{yang2021bpinns}:

\begin{align}
p(\boldsymbol{\theta}) = \prod_{i = 1}^P \phi \left(\frac{\theta_i}{\sigma_\theta} \right),
\end{align}

\noindent where $\boldsymbol{\theta} = (\theta_1, \dots, \theta_P)^{\top}$ is a vector of length $P$ formed by concatenating all parameters in $\{ \textup{vec}(\mathbf{W}_1), \dots, \textup{vec}(\mathbf{W}_{H+1}), \mathbf{b}_1, \dots, \mathbf{b}_{H + 1} \}$ into a single vector; $\phi(\cdot)$ is the probability density function of a standard normal random variate; and $\sigma_{\theta}$ is a common standard deviation applied to all parameters.  Alternatively, we might adopt the scale mixture model that proposed by \cite{blundell2015weight} and used in our previous work \cite{dabrowski2023wildfire_bpinn}:

\begin{align}
p(\boldsymbol{\theta}) = \prod_{i = 1}^P \left( \pi \phi \left(\frac{\theta_i}{\sigma_{\theta, 1}} \right) + (1 - \pi) \phi \left(\frac{\theta_i}{\sigma_{\theta, 2}} \right) \right),
\end{align}

\noindent where $\sigma_{\theta, 1} \ll \sigma_{\theta, 2}$ so that the first component in the scale-mixture defines a spike centered at zero and the second component defines a diffuse density (a ``slab'') also centered at zero.  The mixture proportion $\pi \in [0, 1]$ is used to assign more, or less weight to the spike relative to the slab.

Regardless of the prior distribution that is chosen, we can write the prior distribution over the process dynamics and parameters as  $p(\tilde{u}, \boldsymbol{\theta}):= p(\tilde{u}(\boldsymbol{x}) | \boldsymbol{\theta})p(\boldsymbol{\theta})$.  It is worth noting here that whilst our formulation in (\ref{FFNN}) gives a deterministic output for a given $\boldsymbol{\theta}$, this need not always be the case, and $p(\tilde{u}(\boldsymbol{x}) | \boldsymbol{\theta})$ could itself be made stochastic by making use of Monte Carlo dropout \cite{gal2016dropout} or by including other stochastic elements in the network architecture (e.g., \cite{kingma2013autoencoding}).

\subsection{Likelihood Functions}\label{sec:likelihood}

The final component required to construct a B-PINN is a data model or likelihood function.  The likelihood function will typically contain a number of components, but of paramount importance is the physics dataset $\mathcal{D}_p$.  This dataset comprises a set of $k = 1, \dots, N_p$ collocation points $\left( \boldsymbol{s}^{_{(k)}}_p, t^{_{(k)}}_p \right)$ over the spatio-temporal domain, along with drivers of the fire spread, $\mathbf{w}$, $\mathbf{g}$, $\lambda_1$, $\lambda_2$, and $\lambda_3$ at the collocation points.  This dataset allows the B-PINN to learn from and be constrained by points distributed across the domain of interest and allows for construction of the \emph{physics likelihood} $p(\mathcal{D}_p | \boldsymbol{\theta})$ that has the purpose of minimizing the physics squared error loss, $r(\boldsymbol{s}, t)^2$, defined in (\ref{physics_loss}). When $r(\boldsymbol{s}, t)^2$ is minimized to zero, the neural network has solved the level-set equation (\ref{workingModel}) on the collocation points.  Following our previous work \cite{dabrowski2023wildfire_bpinn}, we define the physics likelihood function as
\begin{align}
    \label{eq:lf}
    p(\mathcal{D}_p | \boldsymbol{\theta}) = \prod_{k=1}^{N_p} \frac{1}{2 \pi \sigma_p^2} \exp \left( - \frac{ r \left( \boldsymbol{s}^{_{(k)}}_p, t^{_{(k)}}_p; \boldsymbol{\theta} \right)^2 }{ 2 \pi \sigma_p^2} \right).
\end{align}

\noindent where $\sigma_p$ is the (often fixed \emph{a priori}) standard deviation for physics that we assign to this type of data.  It is tempting to make, $\sigma_p$ very small in order to assign the highest possible likelihood to $r(\boldsymbol{s}, t)$ near zero. However, it is important to note: (i) the $\tilde{u}$ is an approximation to the level set function $u$ and the optimizer is not guaranteed to find a perfect solution; (ii) arbitrarily small values of $\sigma_p$ can produce unreasonably large values of the likelihood leading to numerical overflow problems and preventing the neural network from exploring the parameter space for $\boldsymbol{\theta}$ during training; and (iii) as we will see, there are also other types of data that also form part of the likelihood function, and the relative values of $\sigma$ that are used for each of these affect their influence in training the B-PINN, and the subsequent predictions.

Observed locations of a fire-front can be efficiently assimilated into the B-PINN's solution to the PDE. This is particularly useful in the wild-fire context as it is very difficult to accurately specify the environmental parameters. For example, it is difficult to accurately specify the rate of spread parameters $\lambda_1, \lambda_2$, and $\lambda_3$ (which depend on fuel type, load, wind, and topography). Model misspecification can lead to errors in predicting the fire-front location, especially over long time-horizons where the error usually grows with time. Uncertainty quantification can assist with estimating the error, but data assimilation provides a means to shift the fire-front's trajectory to be more consistent with \emph{in situ} and remotely sensed observations \cite{Schroeder2014New}.

 Recall that in (\ref{firefront_data}) we defined $\mathcal{D}_u$ as being comprised of $k = 1, \dots, N_u$ noisy measurements of the system state across space and time.  We denoted these measurements as $u^{\star}(\boldsymbol{s}^{_{(k)}}_u, t^{_{(k)}}_u)$.  In reality these are likely to be the position of the fire-front across space and time. As the fire-front is represented by the zero-level-set of the level set function, an observation of the fire-front at $(\boldsymbol{s}^{_{(k)}}_u, t^{_{(k)}}_u)$ must yield $u(\boldsymbol{s}^{_{(k)}}_u, t^{_{(k)}}_u) = 0$. We thus assume that the level-set function at the location of a fire-front observation is Gaussian-distributed with a mean of zero and a variance of $\sigma_u^2$. Again, following past work \cite{dabrowski2023wildfire_bpinn} we define an assimilation likelihood as
\begin{align}
    \label{eq:la}
    p(\mathcal{D}_u | \boldsymbol{\theta}) 
    = \prod_{k=1}^{N_u} \frac{1}{2 \pi \sigma_u^2} \exp \left( - \frac{ (u^{\star}(\boldsymbol{s}^{_{(k)}}_u, t^{_{(k)}}_u))^2 }{ 2 \pi \sigma_u^2} \right).
\end{align}
Note that the fire-front observations do not have to span the entire fire-front, span all time, or be regular. Furthermore, the observations can originate from multiple sources such as point locations determined by firefighters, or a set of points obtained from satellite imagery.  When there are different types of measurements, it may make sense to use different values of $\sigma_u$ for each type to reflect the precision or trustworthiness (i.e. using smaller values of $\sigma_u$ for more precise measurements).

 The further data sources outlined in (\ref{forcing_data}) and (\ref{boundary_data}), are also included in the likelihood function for the original B-PINN paper of \citet{yang2021bpinns}.  These datasets underpin the boundary condition likelihood and the forcing likelihood.  Typically, these would take the form

\begin{align}
    p(\mathcal{D}_b | \boldsymbol{\theta}) 
    = \prod_{k=1}^{N_b} \frac{1}{2 \pi \sigma_b^2} \exp \left( - \frac{ (\mathscr{B}(\tilde{u}(\boldsymbol{s}^{_{(k)}}_b, t^{_{(k)}}_b)) - b^{\star}(\boldsymbol{s}^{_{(k)}}_b, t^{_{(k)}}_b))^2 }{ 2 \pi \sigma_b^2} \right),
\end{align}

\noindent and 

\begin{align}
    p(\mathcal{D}_f | \boldsymbol{\theta}) 
    = \prod_{k=1}^{N_f} \frac{1}{2 \pi \sigma_f^2} \exp \left( - \frac{ (\mathscr{N}(\tilde{u}(\boldsymbol{s}^{_{(k)}}_f, t^{_{(k)}}_f)) - f^{\star}(\boldsymbol{s}^{_{(k)}}_f, t^{_{(k)}}_f))^2 }{ 2 \pi \sigma_f^2} \right),
\end{align}

\noindent where  $\mathscr{N}$ and $\mathscr{B}$ are the operators defined in (\ref{diff_operator}) and (\ref{boundary_operator}); $\tilde{u}(\cdot)$ is the output of the B-PINN; with $\sigma_b$ and $\sigma_f$ defining the error that should be associated with observations from each of these sources.  Of note, is that the level set equation in (\ref{workingModel}) does not have a forcing term and so for the remainder of this chapter we do not require $p(\mathcal{D}_f | \boldsymbol{\theta})$ but we have mentioned it here (and elsewhere) for completeness.

At this point, the complete likelihood function for the B-PINN can be defined through the product:

\begin{align}\label{completeLikelihood}
p(\mathcal{D}|\boldsymbol{\theta}) = p(\mathcal{D}_p | \boldsymbol{\theta}) p(\mathcal{D}_u | \boldsymbol{\theta})
p(\mathcal{D}_b | \boldsymbol{\theta})
p(\mathcal{D}_f | \boldsymbol{\theta}).
\end{align}

With the prior that was outlined in Section \ref{BNN}, we can now write the joint distribution of the parameters, state variables, and data as $p(\mathcal{D}, \tilde{u}, \boldsymbol{\theta}) = p(\mathcal{D}|\boldsymbol{\theta})p(\tilde{u}, \boldsymbol{\theta})$ and because the posterior distribution $p(\tilde{u}, \boldsymbol{\theta} | \mathcal{D})$ is proportional to this joint distribution, we now have the necessary model components to probabilistically infer the system state and model parameters.

\subsection{Model Training}

As we saw in the previous sections, the B-PINN allows for weight and bias parameters that comprise $\boldsymbol{\theta}$ to be modeled through probability distributions.  The posterior distribution over the system state and model parameters, after observing data $\mathcal{D}$ can be written as

\begin{align}\label{posterior}
p(\tilde{u}, \boldsymbol{\theta} | \mathcal{D}) = \frac{p(\mathcal{D}|\boldsymbol{\theta})p(\tilde{u}, \boldsymbol{\theta})}{p(\mathcal{D})},
\end{align}

\noindent where the numerator consists of our prior and likelihood, but where the denominator is generally an intractable normalization constant. The posterior distribution describes, probabilistically, our understanding of the parameters and systems state when we combine our data, model, prior distributions, and the weightings applied to the various components of our likelihood ($\sigma_p$, $\sigma_u$, $\sigma_b$, and $\sigma_f$). For neural network models, the intractability of the normalizing constant in (\ref{posterior}) means that the posterior is often estimated using sampling approaches such as Hamiltonian Monte Carlo (HMC) \cite{neal2012mcmc} and variants such as the No-U-Turn Sampler (NUTS) \cite{hoffman2014no}, or approximated using variational inference (VI) \cite{graves2011practical, kingma2014auto, blundell2015weight, blei2017variational}.  Herein, our focus will be on VI, since this can be considerably faster to train than HMC/NUTS even when the number of parameters in the neural network is very large.  

The approach taken in VI is to suppose that the posterior distribution can be approximated by some family of distributions, $\mathcal{Q}$ with parameter vector $\boldsymbol{\omega}$.  For neural networks, such as our B-PINN, $\mathcal{Q}$ is defined over $\boldsymbol{\theta}$ and the family of multivariate normal distributions with diagonal covariance matrices is often chosen for its simplicity (sometimes referred to as a ``mean-field'' approximation).  Training the neural network then amounts to optimizing the parameters of a posterior distribution $q(\boldsymbol{\theta}) \in \mathcal{Q}$ to be ``close'' to the true posterior distribution defined in (\ref{posterior}).  We define ``closeness'' here in terms of the Kullback-Leibler divergence (KL divergence), which has the mathematical definition

\begin{align}
D_{\mathrm{KL}}(p \,\|\, q) := \int_{\boldsymbol{\theta} \in \boldsymbol{\Theta}} p(\boldsymbol{\theta})\, \log \frac{p(\boldsymbol{\theta})}{q(\boldsymbol{\theta})} \, d\boldsymbol{\theta},
\end{align}

\noindent where $p$ and $q$ are the probability density functions for the true posterior and the approximation.  For VI, training the neural network can be framed as the optimization task:

\begin{align}\label{minKL}
    \boldsymbol{\omega}^{\star} := \argmin_{q_{\boldsymbol{\omega}}(\boldsymbol{\theta}) \in \mathcal{Q}} D_{\mathrm{KL}} \left[ q_{\boldsymbol{\omega}}(\boldsymbol{\theta}) || p(\boldsymbol{\theta} | \mathcal{D}) \right].
\end{align}

\noindent But due to the analytical intractability of $p(\boldsymbol{\theta} | \mathcal{D})$, this is reframed instead to maximizing the Evidence Lower BOund (ELBO) (see \cite{blei2017variational}), namely

\begin{align}\label{maxELBO}
    \boldsymbol{\omega}^{\star} := \argmax_{q_{\boldsymbol{\omega}}(\boldsymbol{\theta}) \in \mathcal{Q}} \mathcal{L}(q).
\end{align}

\noindent where

\begin{align}
\mathcal{L}(q) := \mathbb{E}_{q} \left[ \log p(\boldsymbol{\theta}, \mathcal{D}) - \log q_{\boldsymbol{\omega}}(\boldsymbol{\theta}) \right],
\end{align}

\noindent with $\mathbb{E}_{q}$ denoting expectation with respect to the density $q(\boldsymbol{\theta})$, or mathematically $\mathbb{E}_{q}(f(\theta)):= \int_{\theta \in \Theta}f(\theta)q(\theta)d\theta$.  Ultimately, the ELBO allows us to target the same optimization problem in (\ref{minKL}) without evaluating the intractable posterior distribution in (\ref{posterior}) directly. During training the expectation (an integral) is approximated via Monte Carlo integration using a (usually modest) number of samples ($S$):

\begin{align}\label{MCELBO}
\boldsymbol{\theta}_{\phantom{\cdot}}^{_{(i)}} &\sim q_{\boldsymbol{\omega}}(\boldsymbol{\theta}_{\phantom{\cdot}}^{_{(i)}}) \qquad (i = 1, \dots, S), \notag \\
\mathcal{L}(q) &\approx \frac{1}{S}\sum_{i = 1}^S \left[ \log p(\boldsymbol{\theta}_{\phantom{\cdot}}^{_{(i)}}, \mathcal{D}) - \log q_{\boldsymbol{\omega}}(\boldsymbol{\theta}_{\phantom{\cdot}}^{_{(i)}}) \right].
\end{align}

\noindent Sometimes, it can be difficult to obtain a well-calibrated B-PINN by simply targeting the ELBO, and in these situations we can suggest two useful approaches: (i) annealing components of the ELBO; and (ii) pre-training via maximum likelihood.

For the Monte Carlo approximation to the ELBO in (\ref{MCELBO}), we can partition the joint density into the prior and the likelihood and then insert an annealing parameter $\beta$ that can be used to down-weight the contributions from the prior, $p(\boldsymbol{\theta})$, and the approximating posterior density $q(\boldsymbol{\theta})$ \cite{bowman2016generating}.  This gives us the training target of minimizing the loss

\begin{align}\label{MCELBO_anneal}
-\mathcal{L}(q) &\approx -\frac{1}{S}\sum_{i = 1}^S \left[ \log p( \mathcal{D} | \boldsymbol{\theta}_{\phantom{\cdot}}^{_{(i)}}) + \beta \{ \log p(\boldsymbol{\theta}_{\phantom{\cdot}}^{_{(i)}}) - \log q_{\boldsymbol{\omega}}(\boldsymbol{\theta}_{\phantom{\cdot}}^{_{(i)}}) \} \right].
\end{align}

\noindent The idea is to include an annealing scheduler governing the value of $\beta \in [0, 1]$ so that it starts at 0 and over training epochs is increased to 1.  In this way, training begins by targeting the expected value of the likelihood which we defined in (\ref{completeLikelihood}), and is dominated by the data model.  As the annealing parameter is lifted towards a value of 1, the loss function shifts from solely focussing on the data/likelihood, and introduces the other components of the ELBO that arise from the prior and approximating posterior densities.  At $\beta = 1$, minimization of the loss function in (\ref{MCELBO_anneal}) is equivalent to maximizing the ELBO as described in (\ref{maxELBO}).

An obvious challenge that can arise when annealing components of the ELBO is choosing an appropriate schedule for raising the parameter $\beta$ over training epochs.  This leads to a second, simpler, approach which we have also used with success for training B-PINNs, which is to pre-train (non-Bayesian) PINN with the same basic structure (layers, neurons, activation functions etc) as our intended B-PINN.  The PINN is trained to maximize the log-likelihood in (\ref{completeLikelihood}) by using a loss function that is equal to $-\log p(\mathcal{D} | \boldsymbol{\theta})$, where $\boldsymbol{\theta}$ is now just a point estimate for the parameter vector and does not have a prior distribution.  If we denote the final weights for the PINN trained in this fashion as $\boldsymbol{\theta}^{\star}$, then this now provides useful information with which to initialize the parameter vector $\boldsymbol{\omega}$ of our approximating posterior density $q_{\boldsymbol{\omega}(\boldsymbol{\theta})}$.  If we chose to take the family $\mathcal{Q}$, as the family of multivariate normal distributions with diagonal covariance matrix, then $\boldsymbol{\omega} = (\boldsymbol{\mu}^{\top}, \boldsymbol{\rho}^{\top})^{\top}$, where $\boldsymbol{\mu} = (\mu_1, \dots, \mu_P)^{\top}$ is a vector of means and $\boldsymbol{\rho} = (\rho_1, \dots, \rho_P)^{\top}$ is a vector of standard deviations.  A good initialization would then be to set $\boldsymbol{\mu}_0 = \boldsymbol{\theta}^{\star}$ for the mean vector $\boldsymbol{\mu}$, and for the diagonal elements of the covariance matrix, $\boldsymbol{\rho}_0 = \textup{diag}(\epsilon^2\mathbf{1})$.  We suggest $\epsilon$ is set to something small (e.g. 1E-6) to initialize the family of candidate posterior distributions as being concentrated on the maximum likelihood estimate.

In our experience, there are potentially three advantages of pre-training via maximum likelihood compared to simply starting with an annealed ELBO: (i) as already discussed, there is no need to devise an annealing schedule over $\beta$; (ii) when using VI to train the B-PINN, the loss functions in (\ref{MCELBO_anneal}) and (\ref{MCELBO}) suffer from Monte Carlo noise, this can be significant and can slow training; and (iii) the simplicity of the log-likelihood loss function for the PINN makes it faster to train with since there are fewer components, and no need to undertake Monte Carlo integration.  In practice, however, there is no reason that both pre-training and annealing ELBO components cannot both be used.  We conclude this section with an overview of the algorithms that are used to pre-train a PINN using the negative log-likelihood loss (see Algorithm \ref{alg:pinnPreTraining}), and for training the B-PINN using the negative ELBO loss (see Algorithm \ref{alg:bpinnTraining}).  Algorithm \ref{alg:bpinnTraining} includes the components necessary to use either or both initialization approaches discussed here.

\begin{algorithm}
    \caption{PINN pre-training algorithm.}
    \label{alg:pinnPreTraining}
    \begin{algorithmic}[1] 
        \Require Data $\mathcal{D}$, 
        PINN $\tilde{u}_{\boldsymbol{\theta}}(\boldsymbol{x})$, likelihood scale parameters $\sigma_d$, $(d \in \{ p, u, b, f \})$, learning rate $\eta$, batch sizes $\mathcal{B}_d$, and
        the initial level set function $d(\boldsymbol{s})$.
        \State Initialize $\boldsymbol{\theta}$ using Glorot initialization \cite{glorot2010understanding}.
        \While{not converged}
        \State Randomly sample batches, $\mathcal{B}_d$, $(d \in \{ p, u, b, f \})$ of size $B_d$ from the dataset $\mathcal{D}$.
        \State Aggregate into a single batch comprised as $\mathcal{B} = \{ \mathcal{B}_p, \mathcal{B}_u, \mathcal{B}_b, \mathcal{B}_f \}$.
        \State Compute $\tilde{u}_{\boldsymbol{\theta}}(\boldsymbol{x}_i)$ using input samples $\boldsymbol{x}_i$ in $\mathcal{B}$.
        \State Compute the partial derivatives that form $\mathscr{N}(\tilde{u})$ and $\mathscr{B}(\tilde{u})$ for samples $\boldsymbol{x}_i$ in $\mathcal{B}$.
        \State Compute likelihood components $p(\mathcal{D}_d)$ $(d \in \{ p, u, b, f \})$ for data in batch $\mathcal{B}$.
        \State Compute the loss $L = - \log(p(\mathcal{B} | \boldsymbol{\theta}))$ over the batch.
        \State Compute the gradient $\nabla_{\boldsymbol{\theta}} L$ vector of the loss with respect to $\boldsymbol{\theta}$. 
        \State Update the parameters $\boldsymbol{\theta} \leftarrow \boldsymbol{\theta} - \eta \nabla_{\boldsymbol{\theta}} L$.
        \EndWhile \\
        \Return $\boldsymbol{\theta}$
    \end{algorithmic}
\end{algorithm}

\begin{algorithm}
    \caption{B-PINN variational inference training algorithm.}
    \label{alg:bpinnTraining}
    \begin{algorithmic}[1] 
        \Require Data $\mathcal{D}$, 
        PINN $\tilde{u}_{\boldsymbol{\theta}}(\boldsymbol{x})$, pre-training weights $\boldsymbol{\theta}^{\star}$, initial small variance $\epsilon^2$, likelihood scale parameters $\sigma_d$, $(d \in \{ p, u, b, f \})$, learning rate $\eta$, batch sizes $\mathcal{B}_d$, and
        the initial level set function $d(\boldsymbol{s})$.
        \State Initialize $\omega \leftarrow (\boldsymbol{\mu}_0, \boldsymbol{\rho_0})$.
        \State Initialize $\beta = 0$ and an annealing scheduler if annealing  is used, otherwise $\beta = 1$.
        \While{not converged}
        \State Randomly sample batches, $\mathcal{B}_d$, $(d \in \{ p, u, b, f \})$ of size $B_d$ from the dataset $\mathcal{D}$.
        \State Aggregate into a single batch comprised as $\mathcal{B} = \{ \mathcal{B}_p, \mathcal{B}_u, \mathcal{B}_b, \mathcal{B}_f \}$.
        \State Compute $\tilde{u}_{\boldsymbol{\theta}}(\boldsymbol{x}_i)$ using input samples $\boldsymbol{x}_i$ in $\mathcal{B}$.
        \State Compute the partial derivatives that form $\mathscr{N}(\tilde{u})$ and $\mathscr{B}(\tilde{u})$ for samples $\boldsymbol{x}_i$ in $\mathcal{B}$.
        \State Compute likelihood components $p(\mathcal{D}_d)$ $(d \in \{ p, u, b, f \})$ for data in batch $\mathcal{B}$.
        \State Compute the ELBO $\mathcal{L}(q_{\boldsymbol{\omega}},\beta)$ in (\ref{MCELBO_anneal}).
        \State Compute the gradients $\nabla_{\boldsymbol{\omega}} \mathcal{L}(q_{\boldsymbol{\omega}},\beta)$.
        \State Update the parameters $\boldsymbol{\omega} \leftarrow \boldsymbol{\omega} - \eta \nabla_{\boldsymbol{\omega}} \mathcal{L}(q_{\boldsymbol{\omega}},\beta)$
        \State Update $\beta$ according to its annealing schedule (if used).
        \EndWhile \\
        \Return $\boldsymbol{\omega}$
    \end{algorithmic}
\end{algorithm}

\subsection{Best-Practice Implementations}

In the previous subsections, we have provided all of the necessary components used to build and train an B-PINN.  However, there are some additional practices and approaches that can yield substantial improvements to how a B-PINN/PINN performs in practice, and we refer the reader to the work of \citet{wang2023expert} which has provided an excellent basis for us here.  We now cover some of these that we have found to be particularly useful for wildfire modeling in the subsections that follow.

\subsubsection{Non-dimensionalization}\label{noDim}
It is well-known that normalizing the inputs (and sometimes outputs) of neural networks can be integral to achieving good model performance \cite{lecun1998efficient, goodfellow2016deep}.  Typically, in deep learning, the scaling is data-driven: the scales of the inputs and outputs are used to scale these vectors appropriately before training.  However, for a PINN, the scales of the quantities in the neural network output, and derivatives that form elements of the loss function, can have unknown scales.  For this reason, scaling of the inputs to the PINN is driven instead by attributes of the problem itself.  As we saw in Section \ref{sec:likelihood} the likelihood component of the loss function is comprised of terms (e.g. $\tilde{u}$) and derivatives whose magnitudes are unknown.  When left unscaled, this can lead to problems such as one term dominating the loss, or exploding/vanishing gradients that can lead to instability during training.  The solution for a PINN or B-PINN is called \emph{non-dimensionalization}.

Non-dimensionalization involves rescaling time, space, physical parameters, forcings, boundary conditions, and data using some characteristic value.  For example, we might rescale $t, x$ and $y$ to $\mathcal{O}(1)$ rescale using characteristic values $t_c = t_{max} - t_{min}$, and $L_c = \max\{(x_{max} - x_{min}), (y_{max} - y_{min})\}$ for time and length, respectively.  We note that it is atypical to use different length scales for the $x$ and $y$ coordinates unless there is a substantial discrepancy in the aspect ratio of the study area.  Similarly, we must ensure that we scale $\lambda_1$, $\mathbf{w}$, and $\mathbf{g}$ in (\ref{rothermel1}) and (\ref{rothermel2}) in the same manner (i.e. using the same characteristic values), so that they are representative of the dynamics on the transformed/unitless scale:

\begin{align}
    \tilde{t} = \frac{t}{t_c}, ~ \tilde{x} = \frac{x}{L_c}, ~ \text{and} ~ \tilde{y} = \frac{y}{L_c}.
\end{align}

\noindent so that $\tilde{\boldsymbol{s}} = (\tilde{x}, \tilde{y})^{\top}$ Scaling of the other terms follow by first devising a characteristic scale for the velocity of fire spread that we denote $V_c = \frac{L_c}{t_c}$, leading to

\begin{align}
    &\tilde{u} = \frac{u}{L_c}, ~ \tilde{\lambda_1} = \frac{\lambda_1}{V_c}, ~ \tilde{\mathbf{w}} = \frac{\mathbf{w}}{V_c}, ~ \tilde{z} = \frac{z}{L_c}, ~
    \tilde{\mathbf{g}} = \mathbf{g}(\tilde{z}, \tilde{x}, \tilde{y}), \\ 
    &\tilde{\lambda_2} = \lambda_2(\tilde{\boldsymbol{s}}, \tilde{t}, \tilde{u}, \tilde{\mathbf{w}}), ~ \textup{and} ~ \tilde{\lambda_3} = \lambda_3(\tilde{\boldsymbol{s}}, \tilde{t}, \tilde{u}, \tilde{\mathbf{g}}).
\end{align}

\subsubsection{Boundary Conditions} \label{Best::Boundary Conditions}

The boundary condition for the initial level set function can be incorporated into the model as either a soft or a hard constraint.  In our past work \cite{dabrowski2023wildfire_bpinn}, we used a soft constraint whereby the initial fire perimeter was incorporated as data $\mathcal{D}_p$ into the likelihood function component for the boundary condition $p(\mathcal{D}_b  | \boldsymbol{\theta})$ that was discussed in Section \ref{sec:likelihood}.  This is regarded as a soft boundary condition, since the boundary condition is not rigorously enforced.  A useful alternative approach, based on the work of \citet{lu2021hpinn}, uses a hard boundary condition, where we modify the relationship between $u(\boldsymbol{x})$ and the output of the neural network.  Recall, in (\ref{FFNN}) that the output of the neural network, $\tilde{u}(\boldsymbol{x})$, was intended to mimic the level set equation $u(\boldsymbol{x})$, but where we wish to adhere to the initial condition in a more aggressive fashion, we instead define the output of the neural network (e.g., the feed-forward architecture described in (\ref{FFNN})) as $\tilde{a}(\boldsymbol{x})$ and then model


\begin{align}
\tilde{u}(\boldsymbol{x}) &= t\tilde{a}(\boldsymbol{x}) + u_0(\boldsymbol{s}),
\end{align}
\noindent or, expanding the arguments, 
\begin{align}
\tilde{u}((x,y,t)^{\top}) &= t\tilde{a}((x,y,t)^{\top}) + u_0((x,y)^{\top}).
\end{align}

In this form, when $t = 0$, $\tilde{u}(\boldsymbol{x}) = \tilde{u}((\boldsymbol{s}^{\top}, 0)^{\top}) = u_0(\boldsymbol{s})$ and the prediction is exactly the signed-distance function (or alternatively, whatever the function that was chosen for $u_0$). For $t > 0$, the neural network, $\tilde{a}(\boldsymbol{x})$ is required to model an additive component that is scaled by $t$ that provides the predicted level set equation $\tilde{u}(\boldsymbol{x})$. We note that even though this is a linear function of the initial condition, $\tilde(a)$ is a non-linear function and thus $\tilde{u}$ is non-linear function.  In practice, we have found this approach to significantly lower the required training time for the B-PINN, whilst enforcing the boundary conditions.

\subsubsection{Random Generation of Collocation Points}
\citet{wang2023expert} advocates for the use of randomly generated collocation points for each batch used in training, since this leads to improved training and predictive accuracy.  For PDEs such as ours, it is common to use thousands or tens of thousands of sampled collocation points per training step.  Randomly generating the collocation points can work as something of a regularising approach during training, ensuring that the model doesn't simply learn a finite set of training data without the ability to generalize to new locations in space-time.  Our experience is that random sampling of collocation points can make an enormous difference in training a B-PINN of fire-front evolution.

\subsubsection{Architectural Considerations}
There are a number of architectural considerations that can have a significant impact on the predictive performance of a PINN or B-PINN.  One simple consideration is the choice of activation function $\sigma(\cdot)$ used in (\ref{FFNN}), because a PINN/B-PINN has terms that depend on derivatives or $\tilde{u}(\boldsymbol{x})$, such as $\frac{\partial u}{\partial t}$, $\frac{\partial u}{\partial x}$, and $\frac{\partial u}{\partial y}$.  For other physical processes (i.e. not the level-set equation defined in (\ref{basicLevelSet})), the differential operators $\mathscr{N}$ and $\mathscr{B}$ in (\ref{diff_operator}) and (\ref{boundary_operator}) may contain higher-order derivatives, and where this is the case, it is important that the neural network, and therefore the activation functions, also have higher-order derivatives.    For this reason, we typically avoid the use of the rectified linear unit \cite{glorot2011deep} activation function (that only has first derivatives) that is commonly used in many modern neural networks.  Instead, we suggest infinitely differentiable activation functions, with the hyperbolic tangent function having been successfully used in many applications.

\begin{figure}[h]
\centering
\includegraphics[width=1.0\textwidth]{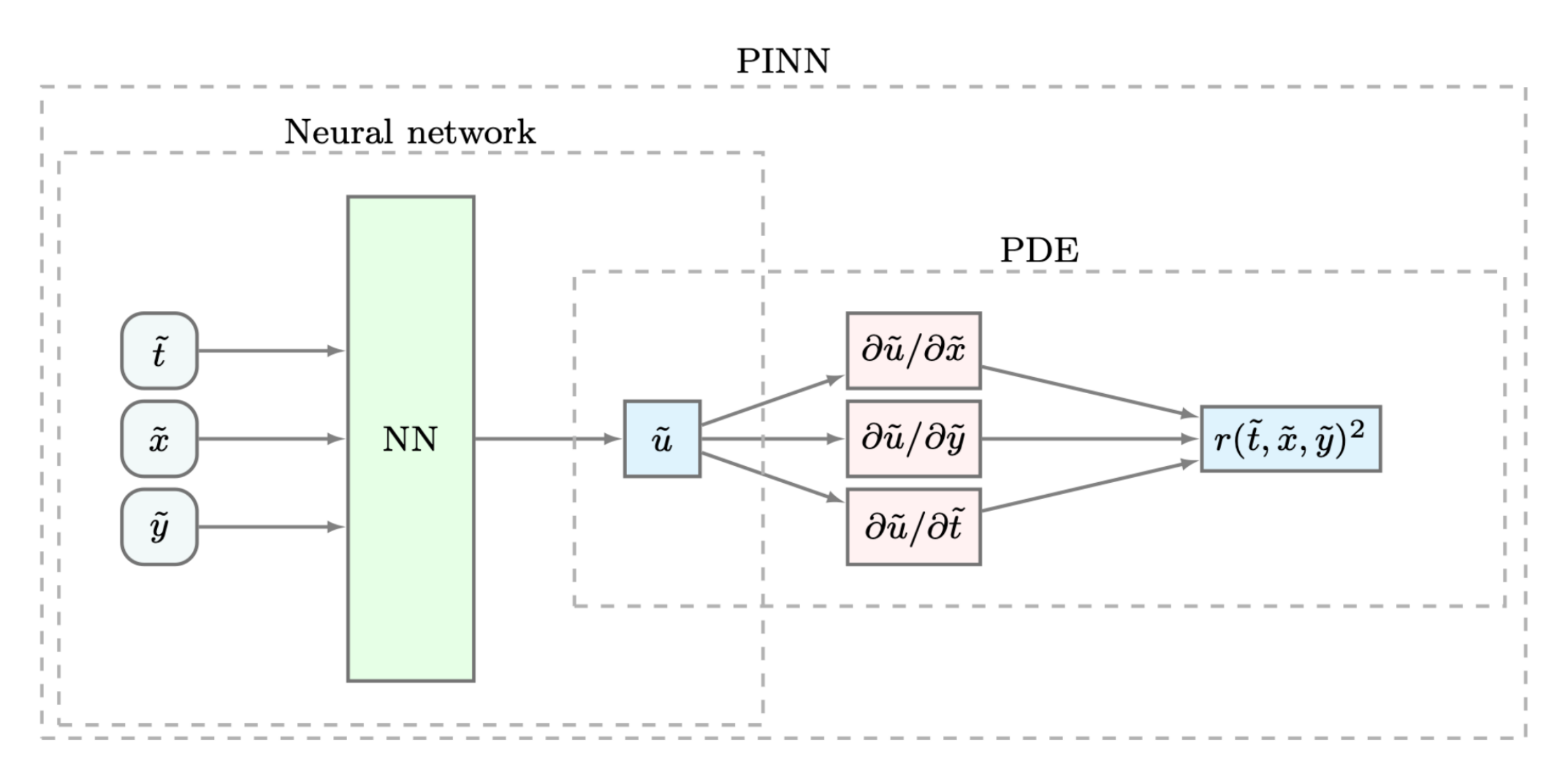}
\caption{A simple architecture showing the inputs and output of the PINN and how the differentiation of the output is used to construct terms necessary for the physics loss.}
    \label{fig:pinnFFNN}
\end{figure}

In Section \ref{BNN} we suggested the use of a simple feed-forward neural network as the prior over the physics in the B-PINN.  Figure \ref{fig:pinnFFNN}, provides a simple conceptual diagram of the inputs and outputs of a PINN and the green box labeled {\tt NN} would be where that neural model would sit.  We see that the partial derivatives of the output are then used to derive useful quantities such as the squared residual error in (\ref{physics_loss}) that is used for training the physics component (see (\ref{eq:lf})) of the likelihood.  Of particular note is that the inputs and outputs of the network (and therefore the partial derivatives defining the PDE), are based on the non-dimensionalized quantities (in concordance with the recommendations of Section \ref{noDim}) rather than on the raw values.

\begin{figure}[h]
\centering
\includegraphics[width=1.0\textwidth]{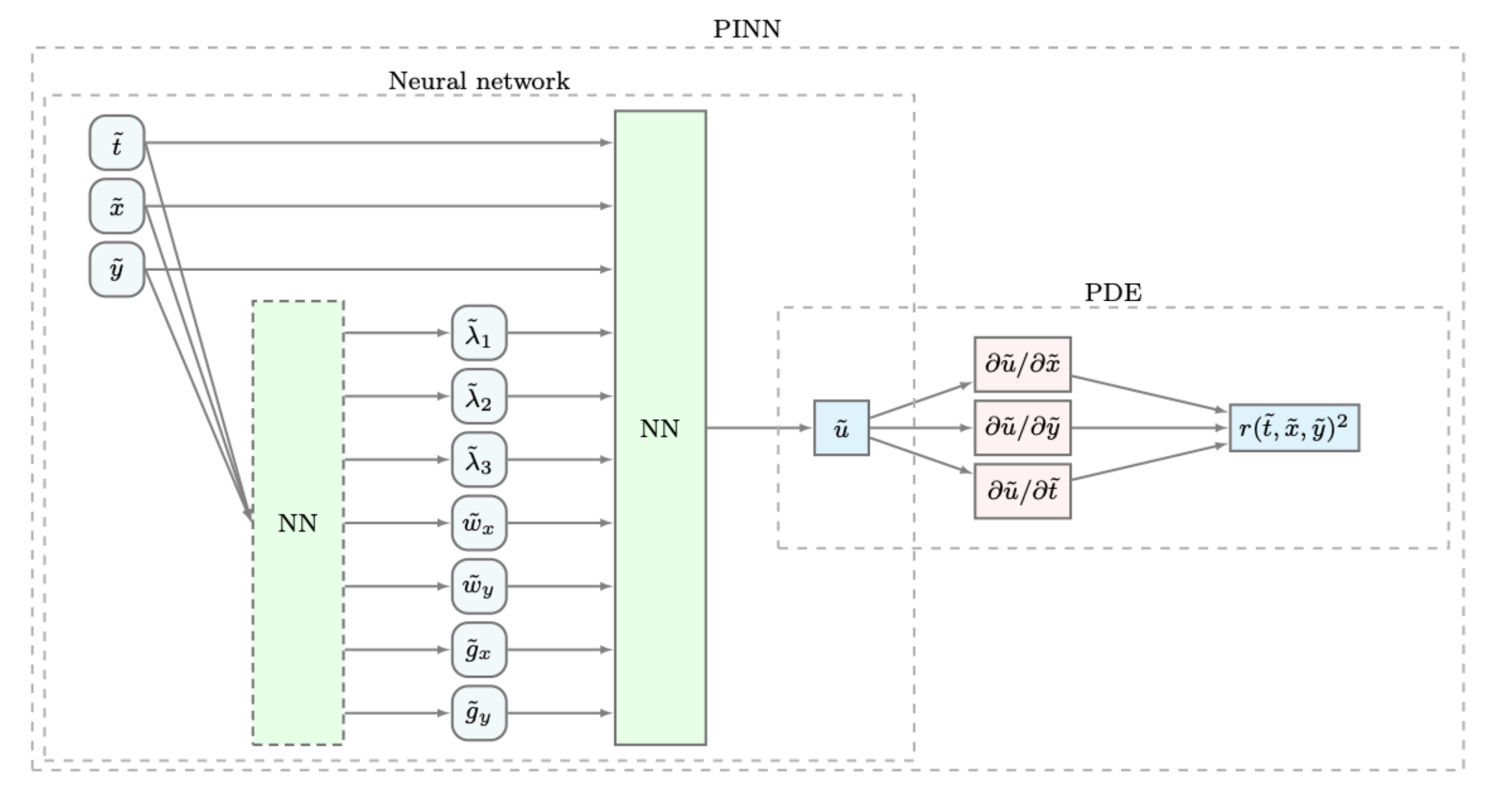}
\caption{A hierarchical architecture where inputs are fed into one neural network (green box with dotted line border) that defines the drivers of fire spread (PDE coefficients) at a location in space-time.  Coefficients and space-time coordinates are input to a second neural network (green box with solid line border) that predicts the PDE solution.  Differentiation of the output is used to construct terms necessary for the physics loss.}
    \label{fig:pinnWithCoeff}
\end{figure}

Of note in Figure \ref{fig:pinnFFNN} is that the neural network shown in green must learn: (i) the dynamics of fire-front evolution; and (ii) how parameters $\tilde{\lambda}_1$, $\tilde{\lambda}_2$, $\tilde{\lambda}_3$, wind fields $\tilde{\mathbf{w}}(\tilde{\boldsymbol{s}}, \tilde{t})$, and topographic gradients $\tilde{\mathbf{g}}(\tilde{\boldsymbol{s}}, \tilde{t})$ vary over space and time.  Whilst the architecture is simple, there may be advantages to modularising the network to something more like Figure \ref{fig:pinnWithCoeff}.

The architecture shown in Figure \ref{fig:pinnWithCoeff} splits the two learning task between two subnetworks.  The first network is tasked with predicting the PDE coefficients for a given coordinate in space-time (since wind, topographic slope and rates of spread can vary across space and time), this often involves learning an interpolating field for these quantities.  Having a separate subnetwork for this interpolation provides transparency into how well this is being done and where improvements may be needed.  In contrast, the network in Figure \ref{fig:pinnFFNN} has no such interpretability.  Similarly, the second neural network in Figure \ref{fig:pinnFFNN}, tasked with learning the fire-front dynamics given the coefficients, can be interrogated as to whether there are deficiencies in the learning of the physics without any conflation about the learning of the PDE coefficients.

In the simplest implementation of this hierarchical architecture shown in Figure \ref{fig:pinnWithCoeff}, one could train the first architecture offline and plug this into the PINN.  However, this architecture could also be used in data-assimilation settings where the inputs to the neural network could go beyond $\tilde{t}$, and $\tilde{\boldsymbol{s}}$ and include scenario-specific hyper-parameters that influence these coefficients.  With such an architecture, the B-PINN could be used to undertake prediction of the fire-front evolution as well as inverse modeling regarding the scenario and the relevant coefficients in that setting.

Another architectural consideration is that when modeling wildfires using the level set equation, shocks and discontinuities can arise in the governing PDE. These may result from abrupt changes in solution gradients or propagation speed, for example due to rapid variations in driving factors such as wind or interactions with complex terrain. Such behavior can lead to stiffness, characterized by large disparities in the spatial and temporal scales of the problem. This scale disparity can induce instability in numerical solvers (e.g., level set methods) and lead to ill-conditioned optimization problems for PINNs. Shocks are typically associated with high-frequency components and large spatio-temporal gradients, which neural networks often struggle to represent due to spectral bias \cite{rahaman2019spectral}. As a result, neural networks tend to smooth out these features, effectively ignoring sharp fronts. For example, a wildfire PINN may fail to resolve small obstructions or fine-scale geometric features, such as convoluted shoreline boundaries. 

Random Fourier Feature (RFF) embeddings \cite{tancik2020fourier} provide a very effective approach to handle the spectral bias problem in neural networks, especially in PINNs \cite{wang2023expert}. The approach is to map the input coordinates into high-frequency signals via an embedding layer before inputting them into a neural network. In general, given an input vector $\boldsymbol{x} \in \mathbb{R}^d$, the embedding layer provides a mapping $\gamma : \mathbb{R}^d \rightarrow \mathbb{R}^{2m}$ ($d < 2m$) given by
\begin{align}
    \gamma(\boldsymbol{x}) = 
    \begin{bmatrix}
        \cos (2 \pi \mathbf{F} \boldsymbol{x}) \\
        \sin (2 \pi \mathbf{F} \boldsymbol{x})
    \end{bmatrix}
\end{align}
where $\mathbf{F} \in \mathbb{R}^{m \times d}$ is the Fourier basis matrix, with each entry sampled from a Gaussian distribution $\mathcal{N}(0, \sigma_e^2)$. The standard deviation $\sigma_e > 0$ is a hyperparameter that sets the characteristic frequency scale of the embedding. \citet{wang2023expert} suggest choosing $\sigma_e$ range $[1, 10]$ . The Fourier basis matrix $\mathbf{F}$ is only sampled once and the values are then fixed during training and evaluation.  In his study, the input vector, $\boldsymbol{x}$, is mapped into an embedding via RFFs to yield $\gamma(\boldsymbol{x})$. This embedding is the input to the PINN neural network.

\begin{figure}[h]
\centering
\includegraphics[width=1.0\textwidth]{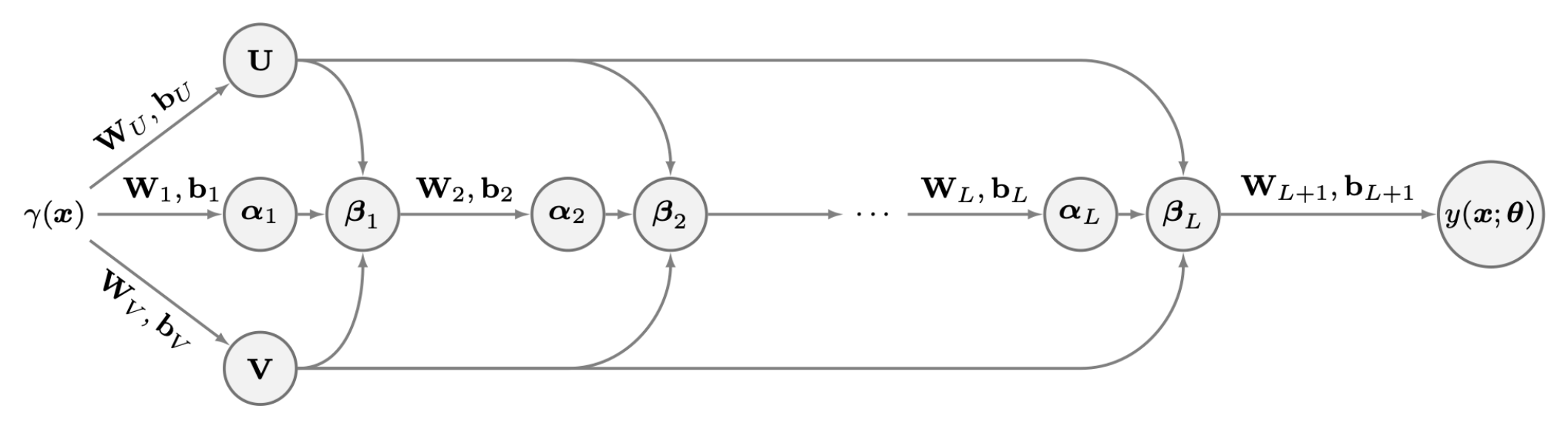}
\caption{The Gated Residual Fourier Embedding (GRFE) architecture developed from the architecture in \citet{wang2021understanding} in conjunction with some of the recommendations in \citet{wang2023expert}.}
    \label{fig:pinnMlpMod}
\end{figure}

 \citet{wang2021understanding} propose an architecture that is inspired by transformer models \cite{vaswani2017attention} that has residual connections \cite{he2016resnet}. Let $\sigma(\cdot)$ denote an activation function (typically $\textup{tanh}(\cdot)$), $\mathbf{W}$ denote weight matrices, $\mathbf{b}$ denote bias vectors, and a batched RFF embedded input $\gamma(\boldsymbol{x}) \in \mathbb{R}^{m}$. The output of an $L$-layered neural network can be written as \cite{wang2021understanding,wang2023expert}
\begin{align}
    \mathbf{U} &= \sigma \left( \mathbf{W}_{U} \gamma(\boldsymbol{x}) + \mathbf{b}_{U} \right), \nonumber \\
    \mathbf{V} &= \sigma \left( \mathbf{W}_{V} \gamma(\boldsymbol{x}) + \mathbf{b}_{V} \right), \nonumber \\
    \boldsymbol{\alpha}_{l} &= \sigma \left( \mathbf{W}_{l} \boldsymbol{\beta}_{l-1} + \mathbf{b}_{l} \right), \quad  &(l=1, \dots, L), \label{FourierNN} \\
    \boldsymbol{\beta}_{l} &= \boldsymbol{\alpha}_{l} \odot \mathbf{U} + \left( 1 - \boldsymbol{\alpha}_{l} \right) \odot \mathbf{V}, &\quad (l=1, \dots, L), \nonumber \\
    y &= \mathbf{W}_{L+1} \mathbf{\boldsymbol{\beta}}_{L} + \mathbf{b}_{L+1}, \nonumber 
\end{align}
where $\boldsymbol{\beta}_{0} = \gamma(\boldsymbol{x})$ and we write $y = y(\boldsymbol{x}; \boldsymbol{\theta}) \in \mathbb{R}$ as the output of the neural network.  The model parameters $\boldsymbol{\theta}$ comprise the set of weight matrices and bias vectors. The model is illustrated in Figure \ref{fig:pinnMlpMod} and for clarity, we will refer to this as a Gated Residual Fourier Embedding (GRFE) architecture. The key components of the architecture are that the prediction is derived from a library of randomly generated Fourier basis functions that is determined \textit{a priori}.  The input vector, $\boldsymbol{x}$, is embedded into this basis and non-linear functions of these are retained in $\mathbf{U}$ and $\mathbf{V}$.  The final output $y$ is created as a linear function of $\boldsymbol{\beta}_L$ which is itself a learned combination of $\mathbf{U}$ and $\mathbf{V}$.  The residual connections from $\mathbf{U}$ and $\mathbf{V}$ assist in mitigating vanishing and exploding gradients, and allow the projection of $\boldsymbol{x}$ onto the Fourier basis to be used at deeper layers of the network.

\section{Example: Evolution of a Fire-front in a Complex Landscape}

Here we compare the performance of the architectures presented in Figures \ref{fig:pinnFFNN} and \ref{fig:pinnWithCoeff} that were introduced in this chapter, with a focus on: (i) learning the dynamics of the level set equation; and (ii) modeling uncertainty regarding the position of the fire-front.  Rather than using a simple FFNN as the physics prior for the B-PINN, we adopt the GRFE architecture presented in Figure \ref{fig:pinnMlpMod} and in (\ref{FourierNN}).  For the example that follows, the reader should interpret the neural networks shown with a green box and having a solid border in Figures \ref{fig:pinnFFNN} and \ref{fig:pinnWithCoeff} as having a GRFE rather than FFNN architecture.  We refer to these two architectures as {\tt GRFE-S} and {\tt GRFE-H} respectively, with the letter after the dash indicating the ``simpler'' and ``hierarchical'' architectures.  In the case of {\tt GRFE-H}, a pre-trained simple FFNN was used for the PDE coefficient model that is shown in the green box with dashed border in Figure \ref{fig:pinnWithCoeff}.

\begin{figure}[h]
\centering
\includegraphics[width=1.0\textwidth]{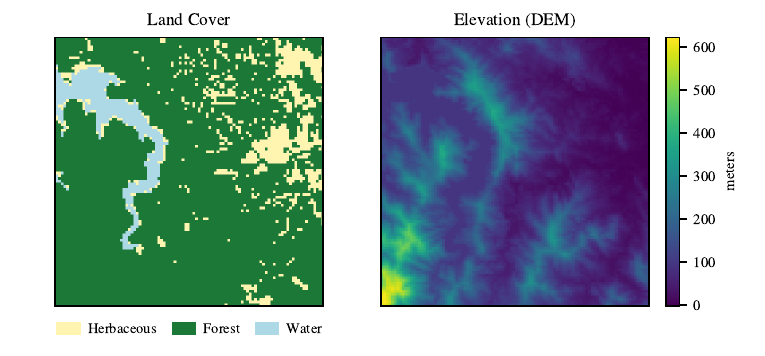}
\caption{Land attributes and topography used for the hypothetical fire used to illustrate the B-PINN for fire-front prediction.}
    \label{mapLandscape}
\end{figure}

We consider a hypothetical fire on the landscape shown in Figure \ref{mapLandscape}, and located next to the Hinze Dam in Queensland, Australia.  We model the landscape as having two fuel classes, in addition to inflammable water bodies that provide barriers and create a sharp change in the gradients in the PDE regarding fire-front advancement.  The landscape also includes a variety of topographic features that influence the advancement of the fire in response to the topographic gradient.  These aspects of the study area made this a useful and interesting test-case for comparing the architectures presented here.

The fire is initiated as a circle using the conical signed distance function:

\begin{align*}
u_0(x, y, t = 0) = \sqrt{(x - x_0)^2 + (y - y_0)^2} - r,
\end{align*}

\noindent where $r$ is the radius of the fire-front at time $t = 0$, and where the center of the circle is located at coordinate $(x_0, y_0)$.  For the random Fourier embedding used as an input to our neural networks, we used $\sigma_e = 50$.  Given the synthetic nature of our example and a desire to assess the performance of these architectures at emulating the ``true'' underlying physics, we trained the B-PINN using only: (i) the physics likelihood component of the loss (see (\ref{physics_loss})) and hard boundary conditions discussed in Section \ref{Best::Boundary Conditions}.  We pre-trained using a standard (non-Bayesian) PINN using full-batch training (i.e. where there was a single batch per epoch) with 100,000 randomly generated collocation points per epoch, for 50,000 epochs.  The B-PINN was then initialized with the variational distribution centered on the pre-trained PINN and using an annealed ELBO as presented in (\ref{MCELBO_anneal}).  Training of the B-PINN involved full-batch training of 10,000 random collocation points per epoch for 5,000 epochs.  For the annealed ELBO, we used a sigmoid function that started with $\beta = 0$ and reached $\beta = 0.5$ after 17\% of the total number of epochs.  In training both the PINN and the B-PINN, we used a fixed learning rate of $\eta = 1 \times 10^{-3}$.

When trained on a single compute node with an NVIDIA H100 GPU, the PINN used for pre-training took 22 minutes to converge, and following this, the training of the B-PINNs took approximately 2 minutes.  Based on this, we considered that training was likely rapid enough for these models to be deployed in an operational setting of data-assimilation and fire-front forecasting.

\begin{figure}[h]
\centering
\includegraphics[width=0.65\textwidth]{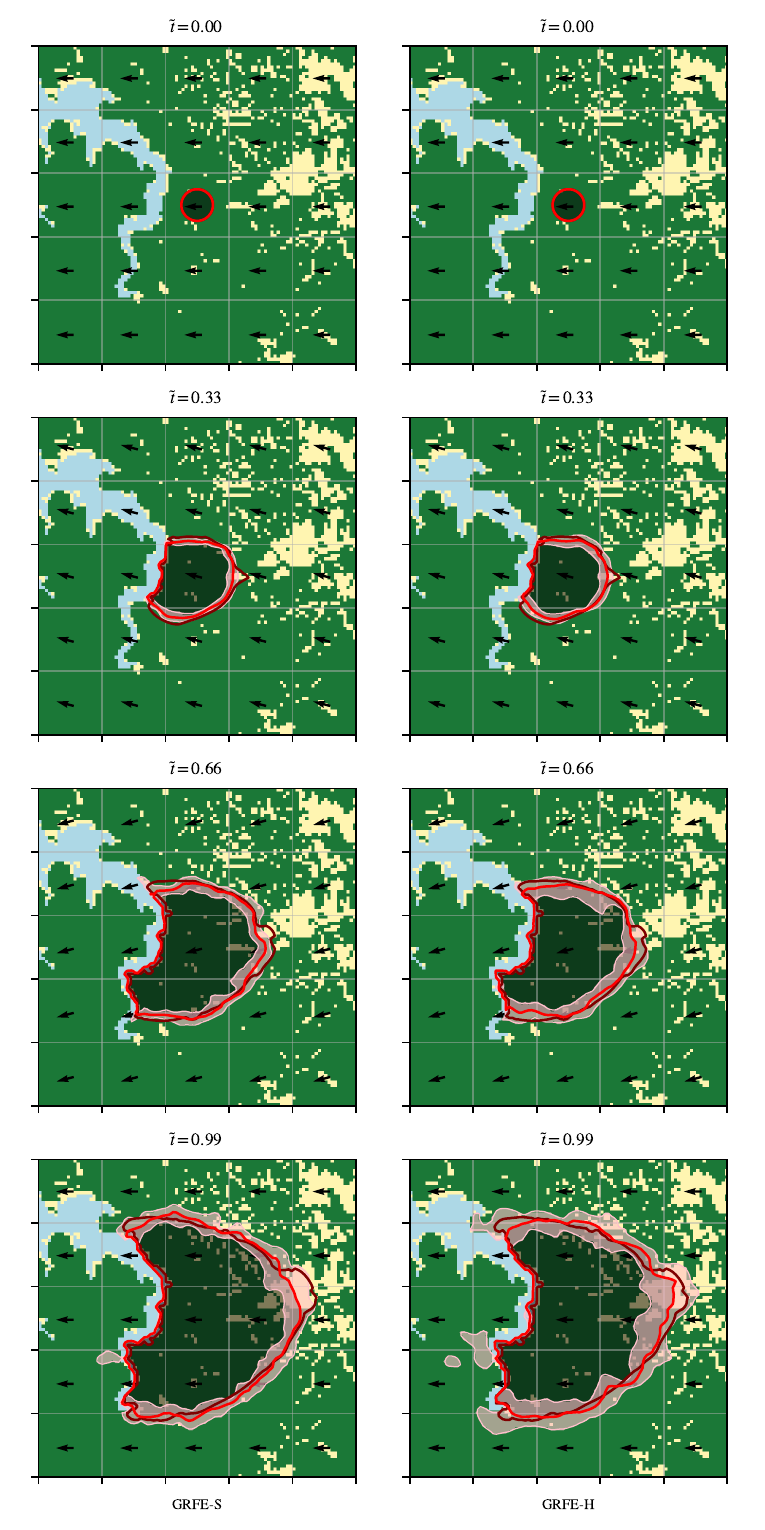}
\caption{Evolution of the hypothetical fire-front over time with the assumed dynamics under the level set equation shown in dark red, the posterior mean fire-front of the B-PINN shown in bright red, and the 95\% prediction interval for the fire-front shown in pink.  The dark central area internal to the fire-front is the burnt area.  Left column: simpler GRFE non-hierarchical architecture as per Figure \ref{fig:pinnFFNN}.  Right column: GRFE hierarchical architecture as per Figure \ref{fig:pinnWithCoeff}.}
    \label{fireEvolution}
\end{figure}

Figure \ref{fireEvolution} compares the fire-front dynamics in our experimental landscape, showing the posterior mean of the fire-front from the B-PINN (bright red), the true dynamics according to the level-set equation (dark red), and 95\% prediction intervals constructed from samples from the posterior distribution.  We can also see how the dynamics predicted using the hierarchical architecture of Figure \ref{fig:pinnWithCoeff} compare to that of the non-hierarchical architecture of Figure \ref{fig:pinnFFNN}.  In general, there is reasonably good agreement (for both B-PINN architectures) between the posterior mean predicted fire-front of the B-PINN (bright red contour) with the numerical solution of the level set equation (dark red contour).  Of particular note is the way that both of these contours conform to the impassable barrier provided by the waterbody and that the pathologies observed by \citet{dabrowski2023wildfire_bpinn}, where the fire passes through the barrier have been largely overcome.  It is also noteworthy that as the dark red contour advances, it tends to be lagged by the bright red contour, with an obvious example being the ``bulge'' on the eastern flank that appears at $\tilde{t} = 0.33$.  These bulges are particularly interesting because they are small-scale, local phenomena and advance in the opposite direction to the wind, demonstrating the fire advancing significantly faster in herbaceous vegetation compared to forest.  

On visual inspection of Figure \ref{fireEvolution}, we also see that {\tt GRFE-S} and {\tt GRFE-H} produce 95\% posterior predictive intervals of the fire-front that seem to do a reasonable job of covering the ``true'' fire-front assumed under the level set equation.  One cannot ignore, however, that at $\tilde{t} = 0.99$, both prediction intervals appear to have penetrated a narrow channel (a single pixel wide) that forms part of the water body.  This is impossible under the assumed physical process.  The artifact arises as a result of the B-PINN having an imperfect representation of the physics and/or the coefficients of the PDE.  In particular, this artifact demonstrates that there may be small but important features in a landscape that may not be well-captured by random collocation points, and that in such circumstances these important features may need to be systematically included in the physics dataset $\mathcal{D}_p$.  It is of note that this phenomena manifests in a more extreme fashion for {\tt GRFE-H}.  This might suggest that the spatial fields for $\lambda_1, \lambda_2$ and $\lambda_3$ interpolated by the responsible sub-network (green box with dashed border in Figure \ref{fig:pinnWithCoeff}) require better training, or more emphasis on impermeable landscape features during training is needed to make predictions more robust.  Despite these small artifacts, these results are a significant improvement on similar issues that were observed in our previous work \cite{dabrowski2023wildfire_bpinn}.

\begin{figure}[h]
\centering
\includegraphics[width=1.0\textwidth]{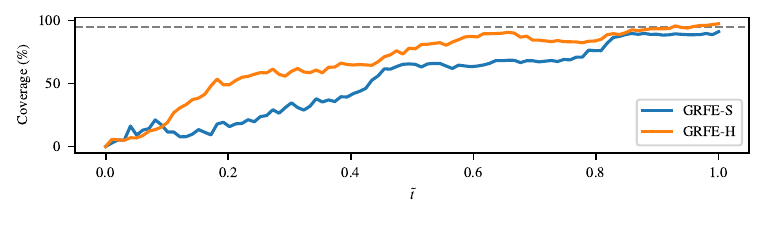}
\caption{Coverage (through time) of the level set equation fire-front by the B-PINN 95\% prediction interval.  We denote the simpler B-PINN that uses GRFE without the hierarchical architecture (Figure \ref{fig:pinnFFNN}) as {\tt GRFE-S} and the GRFE with the hierarchical structure (Figure \ref{fig:pinnWithCoeff}) as {\tt GRFE-H}.  The desired 95\% coverage is shown with a dashed horizontal line.}
    \label{coverage}
\end{figure}

Whilst our prediction intervals appeared quite acceptable under a simple visual assessment in Figure \ref{fireEvolution}, a closer examination gives a more detailed assessment.  Figure \ref{coverage} shows the coverage of 95\% prediction intervals for the B-PINN posterior fire-fronts as they evolve through time.  Coverage is initially very low in both cases and tends to increase over time until it attains close to desired coverage at around $\tilde{t} = 0.9$.  Interestingly, this sort of trend was also observed for one of the fires (named S03) considered in our previous work \cite{dabrowski2023wildfire_bpinn}.  Overall, we observed that coverage by the {\tt GRFE-H} architecture tended to outperform the {\tt GRFE-S} along most of the time axis.

\begin{figure}[h]
\centering
\includegraphics[width=1.0\textwidth]{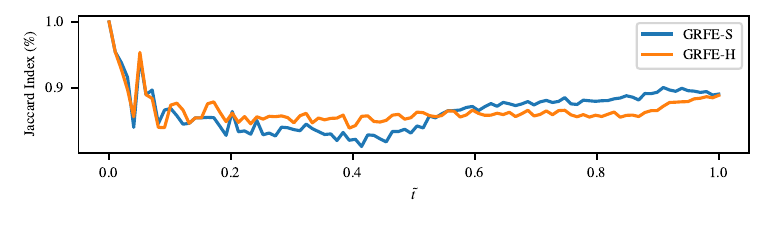}
\caption{Jaccard Indices through time showing the correspondence between the burnt area of the B-PINN posterior mean fire-front and the assumed dynamics under the level set equation.  We denote the simpler B-PINN that uses GRFE without the hierarchical architecture (Figure \ref{fig:pinnFFNN}) as {\tt GRFE-S} and the GRFE with the hierarchical structure (Figure \ref{fig:pinnWithCoeff}) as {\tt GRFE-H}.}
    \label{jaccardIndex}
\end{figure}

In considering the accuracy of the B-PINN in replicating the fire dynamics, we also use the Jaccard index \cite{real1996probabilistic} to assess the similarity in predicting the burned area under the two B-PINN architectures and the dynamics assumed through the level set equation.  The Jaccard index is calculated as:

\begin{align*}
J(A_1, A_2) = \frac{A_1 \cap A_2}{A_1 \cup A_2},
\end{align*}

\noindent where $A_1$ is the burnt area for one of our B-PINN models, $A_2$ is the burnt area assumed under the level set equation, $\cap$ denotes the intersection of the two areas, and $\cup$ denotes the union of the two areas.  When the posterior mean of the B-PINN is in perfect agreement with the ``true'' fire-front, then the Jaccard index has a value of 1.  Jaccard indices of our two B-PINN models as they evolve in time are presented in Figure \ref{jaccardIndex}.  We see that overall the burn area is consistently predicted with a Jaccard index of 0.8 - 0.9 which would indicate good performance.  Both B-PINN architectures achieve very similar results on this metric.

\section{Discussion}\label{sec13}
B-PINNs are powerful machine learning models for replicating the dynamics of complex phenomena driven by differential equations.  We have provided a thorough overview of best practice principles for deployment in modeling the evolution of fire-fronts and demonstrated that B-PINNs have real potential to be used for forecasting and inverse modeling.  The speed with which a B-PINN can be trained is impressive and makes these models useful for near real-time data-assimilation applications.

We demonstrated the use of two architectures that leverage recommendations in \citet{wang2023expert} and that provide an improvement upon B-PINNs for fire-front evolution that were presented in our previous work \cite{dabrowski2023wildfire_bpinn}.  Whilst there tends to be general agreement with the posterior mean predicted fire-front of the B-PINNs and the our ``true'' fire-front, there is still room for improvement when it comes to the quantification of uncertainty along the entire time axis.  In general, we observe that there is generally poor coverage early on in the fire-front evolution which later stabilises.  Similar issues presented themselves in our previous work \cite{dabrowski2023wildfire_bpinn} that looked at an entirely different scenario.

The hierarchical architecture that we presented in Figure \ref{fig:pinnWithCoeff} is particularly interesting where there is an interest in model inversion (e.g. learning spatially varying parameters).  We think that when the inputs to the network go beyond simply $(x, y, t)$ and start to include auxiliary variables that might define different scenarios involving wind direction, fuel load or rates of spread, then observations of the fire-front should allow inference of posterior distributions over these variables.  With this in mind, we also highlight that recent work on parametric PINNs \cite{Sun2020SurrogateFluidFlows} is likely of interest to readers with an interest in model inversion.



\bmhead{Acknowledgements}

The authors wish to thank Josh North at Lawrence Berkeley National Labs for useful discussions regarding pre-training that helped improve this work.








\bibliography{sn-bibliography}

\end{document}